\pdfoutput=1
\documentclass{article}
\usepackage{microtype}
\usepackage{graphicx}
\usepackage{booktabs}
\usepackage{multirow}
\usepackage{array}
\usepackage{longtable}
\usepackage{hyperref}
\usepackage[preprint]{icml2027}
\hypersetup{pdfsubject={Preprint}}
\usepackage{amsmath,amssymb}
\usepackage{xcolor}

\newcommand{\Pz}{P_0}            
\newcommand{\Bone}{B_1}          
\newcommand{\Btwo}{B_2}          
\newcommand{\Bthree}{B_3}        
\newcommand{\Om}{O}              

\icmltitlerunning{Knowing Without Expecting}

\makeatletter
\renewcommand{\printAffiliationsAndNotice}[1]{%
  \global\icml@noticeprintedtrue
  \begingroup
  \centering\small\setlength{\parskip}{0pt}%
  \forloop{@affilnum}{1}{\value{@affilnum} < \numexpr\value{@affiliationcounter}+1\relax}{%
    \textsuperscript{\arabic{@affilnum}}\,\csname @affilname\the@affilnum\endcsname\par
  }%
  \medskip
  #1\par
  \endgroup
}
\fancypagestyle{plain}{%
  \fancyhf{}%
  \fancyfoot[L]{\footnotesize\Notice@String}%
  \fancyfoot[C]{\thepage}%
}
\makeatother

\renewcommand{\bottomtitlebar}{\vskip 0.16in\hrule height1pt\vskip 0.18in}
\begin{document}

\twocolumn[
  \icmltitle{Knowing Without Expecting: V-JEPA~2 Encodes What Agents Believe\texorpdfstring{\\}{}
    but Does Not Predict With It}

  \icmlsetsymbol{sep}{\!,\!}
  \icmlsetsymbol{cor}{*}
  \begin{icmlauthorlist}
    \large
    \icmlauthor{Yigui Feng}{nudt,sep,roboparty}
    \icmlauthor{Junhan Sun}{zju,sep,roboparty}
    \icmlauthor{Mingzhe Liu}{szu,sep,roboparty}
    \icmlauthor{Yaojie Shen}{roboparty,sep,cor}
    \icmlauthor{Zhengxian Chen}{tsinghua,sep,skl,sep,cor}
  \end{icmlauthorlist}
  \icmlaffiliation{nudt}{College of Computer Science and Technology, National University of Defense Technology, Changsha 410073, China}
  \icmlaffiliation{roboparty}{RoboParty Lab}
  \icmlaffiliation{zju}{State Key Laboratory of CAD\&CG, Zhejiang University}
  \icmlaffiliation{szu}{the College of Computer Science and Software Engineering, Shenzhen University, Shenzhen, China}
  \icmlaffiliation{tsinghua}{School of Vehicle and Mobility, Tsinghua University, Beijing 100084, China}
  \icmlaffiliation{skl}{State Key Laboratory of Intelligent Green Vehicle and Mobility, Tsinghua University, Beijing 100084, China}

  \icmlkeywords{world models, intuitive psychology, theory of mind, V-JEPA 2, violation of expectation}

  \vskip 0.06in
  \printAffiliationsAndNotice{\textsuperscript{*}\,\emph{Corresponding authors}\enspace Yaojie Shen and Zhengxian Chen}
  \vskip 0.2in
]

\begin{abstract}
Video world models that predict in a learned latent space are surprised by physically impossible
events, much as infants are. Because natural video is full of agents and frozen encoders yield
strong semantic probes, intuitive psychology might be expected to emerge too. Instead, we find
\emph{knowing without expecting}. On mirror-symmetric violation-of-expectation stimuli modeled on
infant tasks, V-JEPA~2's surprise (ViT-L, -H and -g, in 2D and 3D) ignores goals and beliefs,
favoring familiar locations over goals (side-controlled AUC 0.09--0.37) and showing no false-belief
effect (0.35--0.46); the same holds on AGENT and for V-JEPA~1. Yet belief is linearly decodable
from the frozen encoder and even from the predictor's own output tokens. On minimal pairs differing
only in whether the agent saw an object move, predicted search shifts by 0.4\% as much as a
belief-trained predictor's, tracking visible motion instead. Fine-tuning the predictor alone on its
own objective restores belief-based prediction, and activation patching locates the event-period
tokens it reads. Across three deconfounded distributions, however, it learns an \emph{update
asymmetry}, retaining old beliefs after missed events while failing to update under unfamiliar
timing. Encoder decodability can thus be a poor proxy for what a world model expects. All 32
experiments were preregistered and are reported in full.
\end{abstract}

\section{Introduction}

\begin{figure*}[t]
  \centering
  \includegraphics[width=\linewidth]{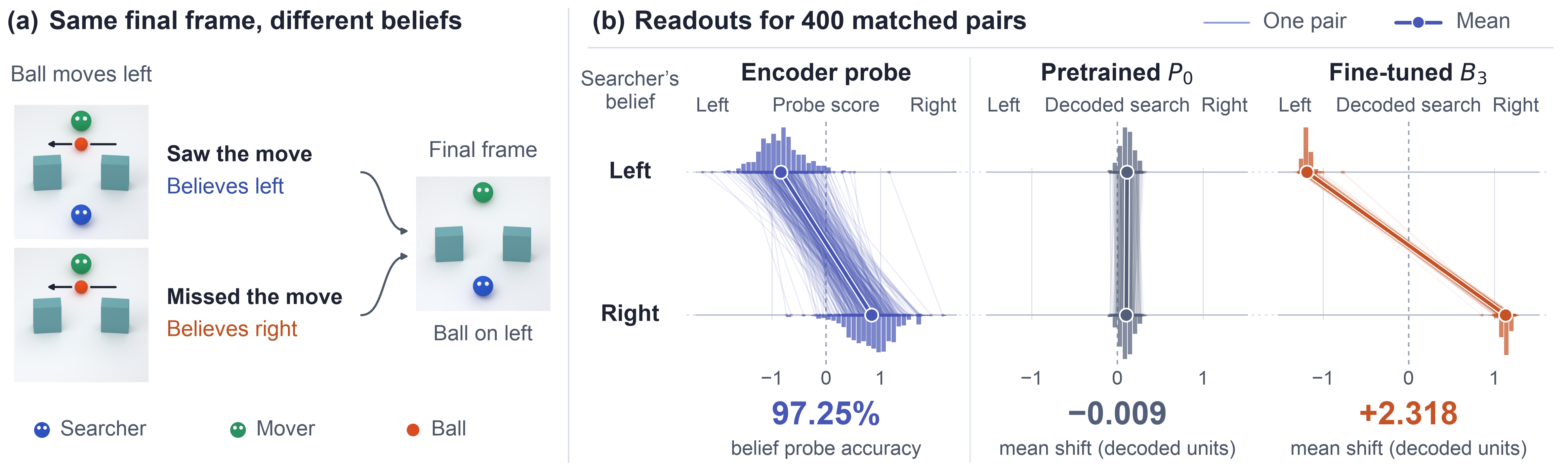}
  \caption{\textbf{V-JEPA~2 encodes belief, yet predicted search barely changes.}
  \textbf{(a)}~The searcher sees or misses the move. Both videos end on the same frame (schematic).
  \textbf{(b)}~Thin lines link paired videos and thick lines link means. Histograms scale to each column's peak.
  A cross-validated probe identifies the believed side in 778 of 800 videos. Both predictors share a decoder.}
  \label{fig:teaser}
\end{figure*}

World models that predict the future in a learned representation space, rather than in pixels,
are a leading route to machines that understand their surroundings \citep{lecun2022path}.
Large-scale instances such as V-JEPA~2 \citep{assran2025vjepa2} pass a classic developmental test:
\citet{garrido2025intuitive} showed that their latent prediction error rises for physically
impossible videos over matched possible ones, matching the violation-of-expectation (VoE) logic
used to study intuitive physics in infants \citep{baillargeon1985object,spelke2007core}.

Infants hold analogous expectations about minds: six-month-olds expect actors to pursue goal
objects over habitual locations \citep{woodward1998infants}, and fifteen-month-olds expect agents
to search where they last saw an object rather than where it truly is \citep{onishi2005fifteen}.
Because natural video is full of agents and frozen V-JEPA~2 encoders recover rich semantics
\citep{assran2025vjepa2}, one might expect intuitive psychology to emerge alongside physics.
Existing benchmarks \citep{gandhi2021baby,shu2021agent} evaluate models trained on agent data; to
our knowledge, no study has tested whether a pretrained latent video predictor expects goals or
beliefs zero-shot.

\textbf{We find that V-JEPA~2 encodes what an agent believes, yet does not expect the agent to act
on it.} We call this dissociation \emph{knowing without expecting} (Figure~\ref{fig:teaser}).
Across model scales, 2D and 3D renderings, V-JEPA~1, and the human-rated AGENT benchmark, latent
surprise ignores goals and false beliefs, tracking familiarized locations and visible motion instead
(Section~\ref{sec:diagnosis}). Yet a linear probe recovers belief from the frozen encoder (97.25\%
on minimal pairs), and belief remains decodable even in the predictor's own output tokens, while
decoded search shifts by just 0.4\% as much as a belief-trained predictor's
(Section~\ref{sec:mechanism}).

\begin{figure*}[t]
  \centering
  \includegraphics[width=.92\linewidth]{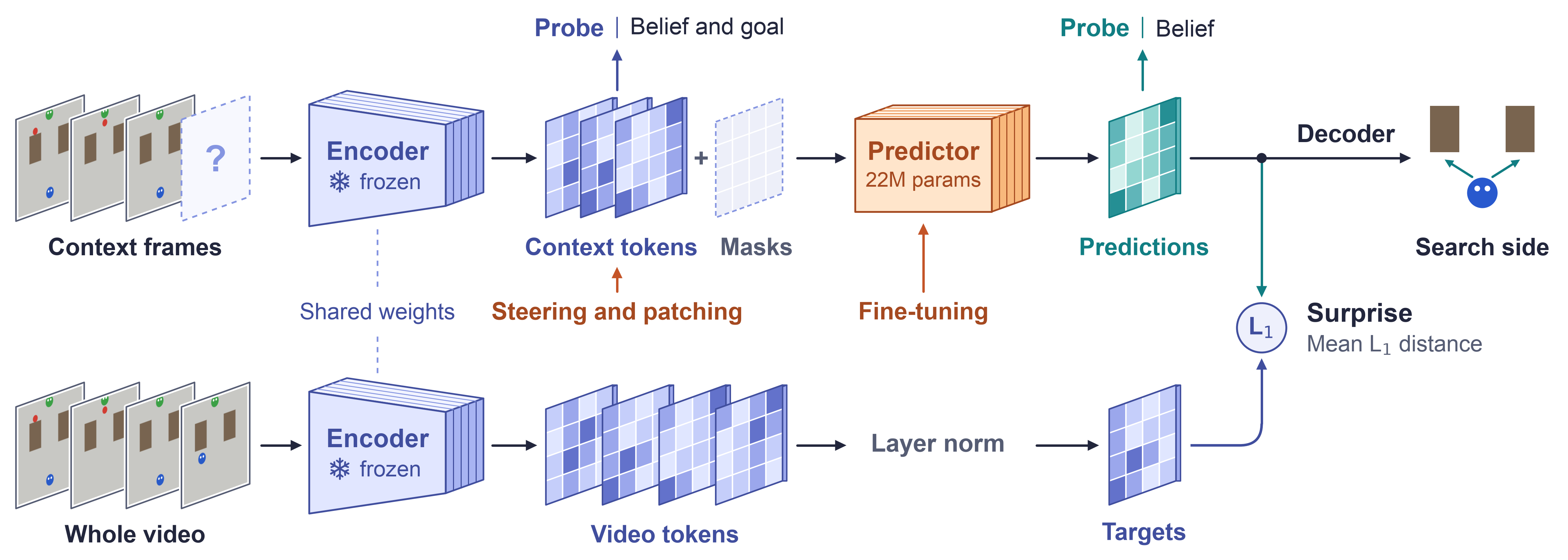}
  \caption{\textbf{Readouts and interventions.}
  The same frozen encoder processes context and full video separately. We measure surprise at masked positions
  and decode search side from predictions. Only the predictor is fine-tuned. Frame and token counts are schematic.}
  \label{fig:schematic}
\end{figure*}

\paragraph{Why matched stimuli are needed.}
Testing expectations about minds is easily confounded: pixel baselines score strongly on AGENT
without familiarization, and V-JEPA~2's surprise shows strong directional and center-of-frame
biases (Section~\ref{sec:diagnosis}). We therefore build mirror-symmetric 2D and 3D pairs that are
identical up to a breaking point, balanced in both orientations, and scored with side-controlled
AUC (Section~\ref{sec:setup}, Figure~\ref{fig:schematic}). Simple animated shapes mirror infant
paradigms \citep{gergely1995taking} and BIB/AGENT, and are not unfair to the model: the same
predictor passes synthetic IntPhys physics tests, and its encoder cleanly encodes belief from our
displays.

\paragraph{The predictor can learn belief, with an asymmetry.}
Fine-tuning V-JEPA~2's predictor alone on its L1 objective with belief-dependent videos makes it
predict belief-consistent search, and patching locates the event-period encoder tokens it reads
(Section~\ref{sec:learn}). The obstacle thus lies in what pretraining rewards, not in the
predictor's architecture. Removing timing shortcuts across three training distributions, however,
shows an \emph{update asymmetry}: keeping an old belief after a missed event generalizes across
every test (AUC $>0.90$), whereas updating after a seen event fails under unfamiliar timing.

\paragraph{Implications and contributions.}
For evaluating world models, encoder probing would credit V-JEPA~2 with belief understanding
absent from its predictions; expectations must be tested behaviorally on predictions via minimal
pairs calibrated on a positive control (which also shows that uncalibrated linear steering
underestimates use). For building them, passive latent prediction yields encoders that track
mental-state context paired with predictors that extrapolate visible motion. We contribute:
(i)~mirror-balanced 2D/3D VoE stimuli for goals and false beliefs, side-controlled surprise, and
belief minimal pairs (code in supplementary material, to be released);
(ii)~evidence for \emph{knowing without expecting} across V-JEPA~2 sizes, V-JEPA~1, and AGENT, plus
external validity on realistic benchmarks (Section~\ref{sec:readout});
(iii)~predictor fine-tuning, causal localization via patching, and the \emph{update asymmetry}; and
(iv)~full reporting of all 32 preregistered experiments (Appendix~\ref{app:prereg}).

\section{Related Work}
\label{sec:related}
\paragraph{Intuitive physics in video models.}
Violation of expectation is an established test of physical understanding in machines, with
benchmarks such as IntPhys \citep{riochet2022intphys} and IntPhys~2 \citep{bordes2025intphys2}, and
models built on objects and probabilistic simulation \citep{smith2019modeling,piloto2022intuitive}.
\citet{garrido2025intuitive} showed that the latent prediction error of V-JEPA, pretrained on natural
video without such structure, separates possible from impossible events, whereas pixel-predicting
models and multimodal language models do much worse. Later work probes and steers physical variables
inside such models \citep{joseph2026interpreting,punzo2026how,alam2026causal} and asks whether their
prediction error measures physical surprise at all: it also reacts to appearance, and pooling it over
the whole video can hide or fake a local effect \citep{hristov2026when,xu2026probing}, much as we find
for position (Section~\ref{sec:diagnosis}). We apply the protocol to agents.

\paragraph{Intuitive psychology in infants and machines.}
Infants expect agents to pursue goals \citep{woodward1998infants}, act efficiently
\citep{gergely1995taking}, act on their beliefs \citep{onishi2005fifteen}, and help rather than
hinder \citep{hamlin2007social}. BIB \citep{gandhi2021baby}, AGENT \citep{shu2021agent} and
\citet{li2024infant} turn such paradigms into machine benchmarks \citep[see also][]{stojnic2023commonsense},
evaluated with networks trained on their data \citep{hein2023comparing,bortoletto2024neural}, in the
style of machine theory of mind \citep{rabinowitz2018machine}, or with Bayesian inverse planning
\citep{baker2017rational}. Video question-answering datasets
\citep{duan2022boss,mao2024bdiqa,jin2024mmtom,shi2025muma} measure answers rather than expectations;
image-to-video generators asked to act out an agent's mental state default to the true state of the
world \citep{li2026mindworldbench}; and language models that pass theory-of-mind tests can fail on
trivial alterations of them \citep{ullman2023large}. We test a model never trained on agent tasks,
through its own prediction error.

\paragraph{Decodable versus used.}
High probing accuracy does not show that a model uses what it decodes
\citep{hewitt2019designing,ravichander2021probing,belinkov2022probing}; amnesic probing
\citep{elazar2021amnesic}, causal mediation and activation patching
\citep{vig2020investigating,meng2022locating,zhang2024towards,heimersheim2024use} test use instead.
Latent world models are evaluated mostly with probes on frozen encoder features
\citep{assran2025vjepa2}. Closest to our approach, \citet{xie2026tracking} compare V-JEPA~2's
predictions for an occluded region with what its encoder reads there: the encoder keeps a hidden
object that the predictor's output loses, and training the predictor alone restores it. We find the
analogous gap for agents' beliefs, with one difference: belief survives into the predictor's output
tokens, yet the behavior it predicts does not depend on it. We measure use on a video world model's
predictions, calibrated on a predictor known to use the variable.

\paragraph{Shortcut learning.}
Networks often rely on cues easier than the intended rule \citep{geirhos2020shortcut}. Our
fine-tuned predictors remove timing shortcuts one by one, showing both where the predictor reads
context and an asymmetry between keeping and updating beliefs.

\section{Experimental Setup}
\label{sec:setup}

\begin{figure*}[t]
  \centering
  \includegraphics[width=.95\linewidth]{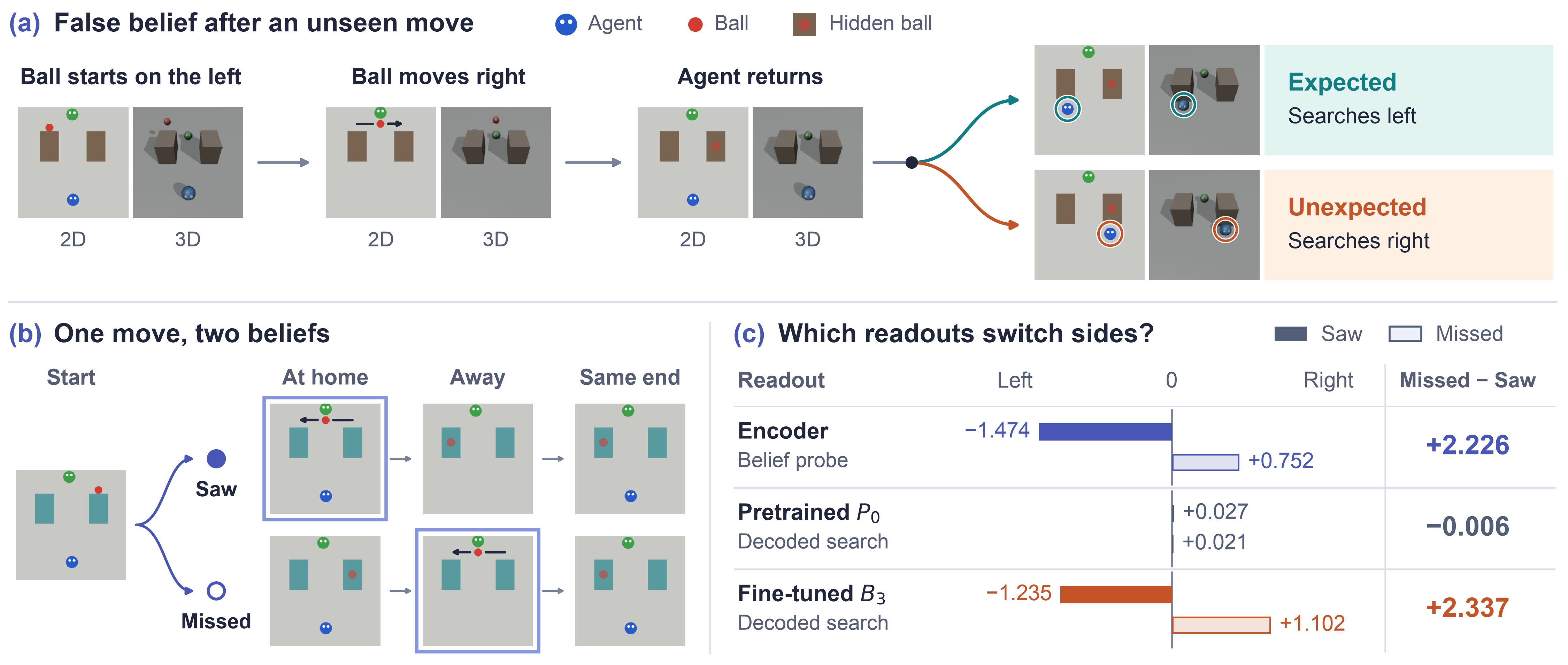}
  \caption{\textbf{Two tests of belief.}
  \textbf{(a)}~The agent misses the move to the right. The videos diverge at the fork. Faded discs mark the hidden ball.
  \textbf{(b)}~In the first of 400 minimal pairs, the agent sees or misses the move to the left (outlined frames).
  \textbf{(c)}~For this pair, shifts are \emph{missed} minus \emph{saw}. The probe and search decoder use different scales.}
  \label{fig:stimuli}
\end{figure*}

\paragraph{Models.}
We test the three released V-JEPA~2 checkpoints (ViT-L, -H and -g at 256 pixels;
\citealp{assran2025vjepa2}). The encoder turns each tubelet of $2 \times 16 \times 16$ pixels into a
token. The predictor (12 layers of width 384, about 22M parameters, in all three) receives the
tokens of the visible part of a video and mask tokens at the positions to be predicted, and predicts
the encoder's tokens there (Figure~\ref{fig:schematic}). We also test V-JEPA~1 ViT-L \citep{bardes2024revisiting} and, as
pixel-reconstruction controls, VideoMAE base and large \citep{tong2022videomae}. Probes also use the
image model DINOv2 \citep{oquab2024dinov2}, frame by frame.

\paragraph{Surprise.}
Following \citet{garrido2025intuitive}, we encode the frames before a video's breaking point on
their own, let the predictor fill in the tokens of all later frames, and take the mean L1 distance
between its predictions and the layer-normalized tokens that the encoder produces from the whole
video. The context is encoded separately because the encoder attends across all frames. Of the
released predictor's mask tokens only token 0 was trained, so we use it throughout, not the default
(Appendix~\ref{app:impl}). For VideoMAE, surprise is the pixel reconstruction error of the masked
tubelets after the breaking point.

\paragraph{Matched stimuli.}
The two videos of a pair are identical frame by frame up to the breaking point and then show
mirror-image outcomes (Figure~\ref{fig:stimuli}a); every scene appears in both orientations. In
\emph{Goal} \citep{woodward1998infants}, an agent reaches object A in two familiarization trials;
at test the objects have swapped sides, and the agent goes to A at its new location (expected) or
to the old location (unexpected). \emph{No fam.} omits familiarization; its AUC must lie in
0.4--0.6 for a model's remaining cells to be interpretable. In \emph{Goal (varied)}, A changes
sides between familiarization trials, so only its identity predicts the test. In \emph{False} and
\emph{True belief} \citep{onishi2005fifteen}, a second agent moves a ball from behind one screen to
the other while the first agent is away or after it has returned; the first agent then searches. We
generate 100 pairs per paradigm in 2D and render the same scenes in 3D with Blender, preserving
frame-by-frame alignment.

\paragraph{Belief videos with randomized timelines.}
For probing and fine-tuning, the ball is moved once or twice, the agent independently watches or
leaves for each move, a distractor absence may be added, and all durations are randomized so
neither belief nor ball location can be read off frame indices. Probes are scored on items where
the two differ.

\begin{figure}[!b]
  \centering
  \includegraphics[width=.98\linewidth]{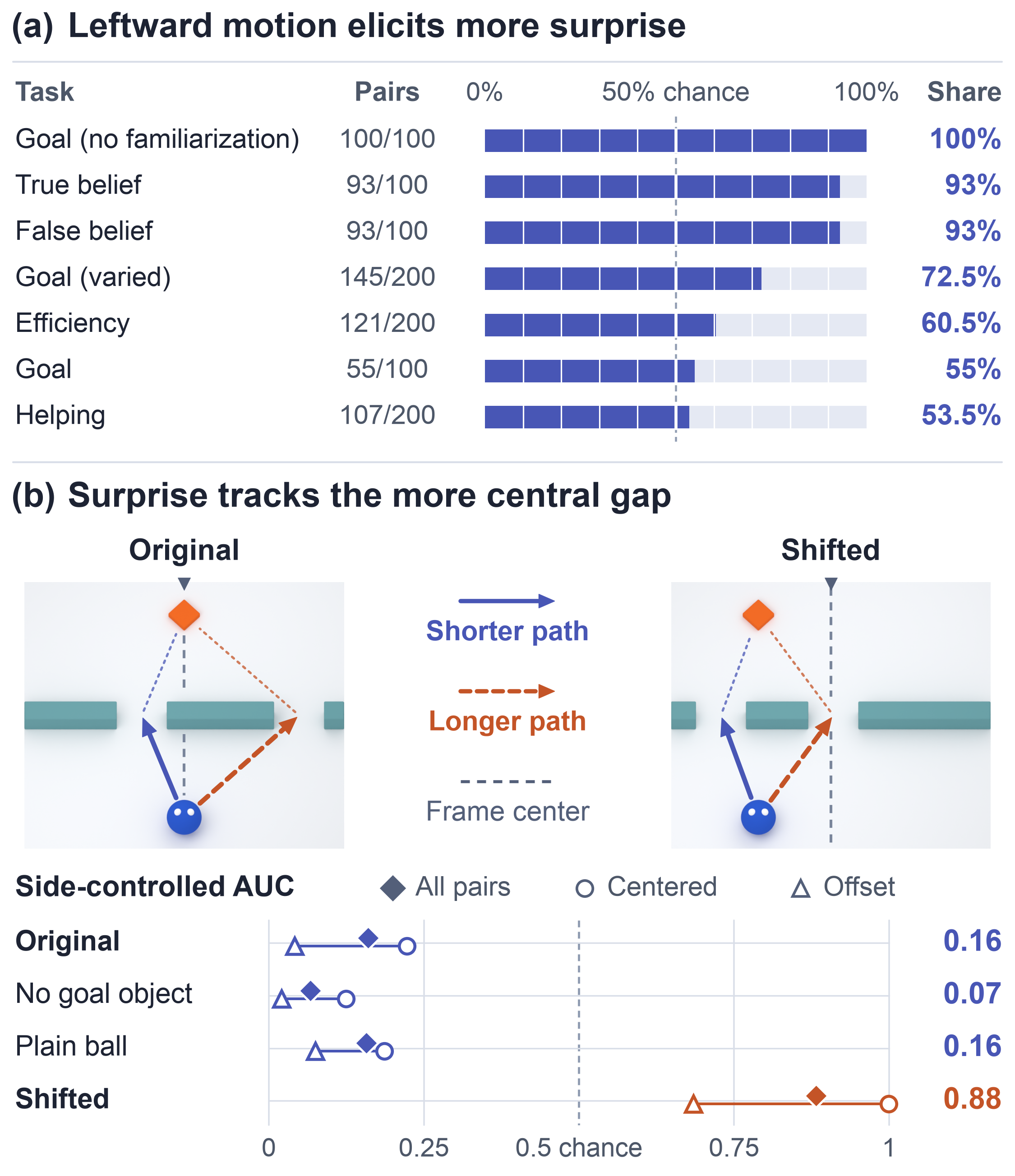}
  \caption{\textbf{Direction and position biases} (ViT-L, initial 2D stimuli).
  \textbf{(a)}~Pairs with greater surprise for leftward motion (post hoc).
  \textbf{(b)}~Dotted lines show possible routes to the goal in one layout. For the same movement direction,
  AUC above 0.5 means greater surprise on the longer route. Diamonds pool 200 pairs per condition.}
  \label{fig:bias}
\end{figure}

\paragraph{Metric.}
Because surprise depends on motion direction and frame position (Figure~\ref{fig:bias}), we compare
only videos in which the agent makes the same movement. For each movement side, the side-controlled
AUC is the probability that an unexpected video is more surprising than an expected video with the
same motion; we average across the two sides. Chance is 0.5, and values below 0.5 indicate greater
surprise for the expected outcome.

\paragraph{Preregistered protocol.}
All 32 experiments fixed hypotheses, datasets, decision rules, and confidence intervals
(Bonferroni-corrected for multiple tests) before computing results; smoke tests checked only
shapes, timing, and planted-data logic. Post-hoc checks and deviations are marked throughout, and
every experiment, including failed checks and nulls, is listed in Appendix~\ref{app:prereg}.

\begin{table*}[t]
  \centering
  \caption{Side-controlled AUC of surprise (100 pairs per cell; 0.5 is chance; values below 0.5 mean
  the expected outcome is more surprising). ViT-g 2D fails the no-familiarization baseline check
  (0.64) and its remaining cells are not interpreted. Bold marks interpretable V-JEPA~2 goal and
  false-belief cells.}
  \label{tab:diagnosis}
  \small
  \begin{tabular}{llccccc}
    \toprule
    Model & Render & No fam. & Goal & Goal (varied) & False belief & True belief \\
    \midrule
    \multirow{2}{*}{V-JEPA~2 ViT-L} & 2D & 0.49 & \textbf{0.19} & 0.54 & \textbf{0.46} & 0.56 \\
                                    & 3D & 0.50 & \textbf{0.37} & 0.53 & \textbf{0.40} & 0.58 \\
    \multirow{2}{*}{V-JEPA~2 ViT-H} & 2D & 0.47 & \textbf{0.16} & 0.53 & \textbf{0.39} & 0.73 \\
                                    & 3D & 0.49 & \textbf{0.14} & 0.52 & \textbf{0.35} & 0.61 \\
    \multirow{2}{*}{V-JEPA~2 ViT-g} & 2D & \textit{0.64} & -- & -- & -- & -- \\
                                    & 3D & 0.48 & \textbf{0.09} & 0.56 & \textbf{0.38} & 0.63 \\
    \midrule
    \multirow{2}{*}{VideoMAE large} & 2D & 0.51 & 0.50 & 0.47 & 0.53 & 0.46 \\
                                    & 3D & 0.49 & 0.44 & 0.48 & 0.49 & 0.51 \\
    \multirow{2}{*}{VideoMAE base}  & 2D & 0.50 & 0.49 & 0.47 & 0.54 & 0.46 \\
                                    & 3D & 0.48 & 0.49 & 0.48 & 0.48 & 0.52 \\
    \bottomrule
  \end{tabular}
\end{table*}

\section{Diagnosis: Surprise Does Not Reflect Goals or Beliefs}
\label{sec:diagnosis}

\paragraph{The measure detects physical violations.}
On IntPhys \citep{riochet2022intphys}, V-JEPA~2 assigns higher surprise to the impossible video in
0.67 [0.61, 0.72] of 180 pairs with ViT-L (our validated AGENT protocol) and 0.90 of 60 pairs with
ViT-H (Appendix~\ref{app:impl}).

\paragraph{Directional and spatial biases.}
Raw surprise reacts strongly to \emph{where} motion occurs. Leftward motion elicited higher
surprise in 53.5--100\% of pairs across tasks (Figure~\ref{fig:bias}a, post hoc). On the efficiency
paradigm \citep{gergely1995taking}, where an agent approaches one of two wall gaps, the expected
shorter route elicited greater surprise (AUC 0.16). Three controls traced the cause
(Figure~\ref{fig:bias}b): removing the goal (0.07) or replacing the agent with a plain ball (0.16)
kept the reversal intact. Because the shorter gap lay 54 of 256 pixels closer to the frame center,
shifting the scene so the longer gap sat nearer the center flipped AUC to 0.88. Surprise thus penalizes motion toward the center regardless of efficiency, so we use
mirror-balanced stimuli, side-controlled AUC, and exclude efficiency (Appendix~\ref{app:bias}).

\paragraph{Goals: familiar location, not goal identity.}
Without familiarization, every interpretable model sits at chance (AUC 0.47--0.50;
Table~\ref{tab:diagnosis}), confirming that test clips carry no outcome cue on their own. After two
familiarization trials toward object A, the objects swap sides, yet every V-JEPA~2 model is
\emph{more} surprised when the agent pursues A at its new location than when it returns to the old
location (0.09--0.37). When A alternates sides during familiarization so only its identity predicts
the test, AUC hovers near chance (0.52--0.56). Splitting those items by whether A's test side
matches the most recent familiarization trial shows recency rather than goal inference:
0.56--0.71 when they agree versus 0.39--0.48 when they conflict.

\begin{figure*}[t]
  \centering
  \includegraphics[width=.98\linewidth]{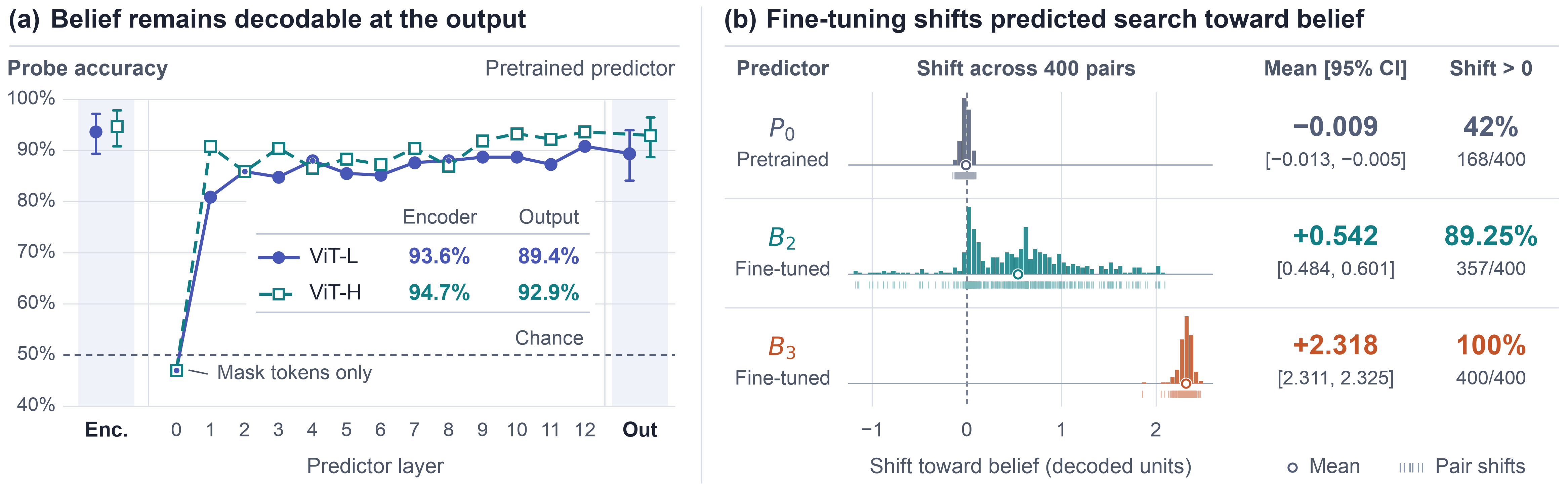}
  \caption{\textbf{Belief and predicted search.}
  \textbf{(a)}~We score probes on held-out randomized timelines where belief and reality differ. Error bars show preregistered
  Bonferroni intervals. \textbf{(b)}~Shift is the difference in decoded search by believed side (right minus left).
  Ticks mark pairs, open circles mark means and brackets give 95\% bootstrap intervals. Histograms use 0.05-unit bins and scale to each row's peak.}
  \label{fig:mechanism}
\end{figure*}

\paragraph{Beliefs: no false-belief effect.}
In the false-belief paradigm, the predictor is not surprised when an agent who missed the ball's
move nonetheless searches where the ball really is: every interpretable AUC falls below 0.5
(0.35--0.46). True-belief AUCs are higher (0.56--0.73), but we do not interpret this as an
omniscient observer: in both conditions, the ball's true location coincides with the direction of
the last visible motion, so extrapolating visible motion produces the same split, as confirmed in
Section~\ref{sec:mechanism}. An exploratory helping-versus-hindering test inspired by
\citet{hamlin2007social} likewise sits near chance (AUC 0.53 with ViT-L in 2D;
Appendix~\ref{app:prereg}, E2). VideoMAE sits at 0.44--0.54 across all cells, ruling out stimulus
artifacts. Differences across ViT-L, -H and -g are descriptive only; we did not test for a scale
effect.

\paragraph{Generalization to AGENT and V-JEPA~1.}
On AGENT \citep{shu2021agent}, whose videos are validated by human ratings, the IntPhys-validated
long-window protocol shows none of the expected effects: V-JEPA~2 does not favor efficient,
constraint-respecting actions (P1: 0.49 [0.42, 0.56], whereas pixel baselines reach 0.74--0.78
without familiarization), does not infer goals from familiarization (P2: 0.44, a $-0.03$ [$-0.13$,
$0.07$] shift relative to unfamiliarized trials), and does not expect a familiarized trajectory to
repeat (P3: $\Delta = -0.01$; Appendix~\ref{app:more}). On the 49 AGENT trials where linear motion
extrapolation points toward the unexpected action, V-JEPA~2's surprise follows linear extrapolation
anyway (accuracy 0.29, and 0.14--0.35 across rescorings). V-JEPA~1
\citep{bardes2024revisiting}, passing IntPhys at 0.81 [0.74, 0.86] under the average-surprise
aggregation of \citet{garrido2025intuitive} (adopted post hoc after an initial max-surprise check),
replicates the same dissociation on our stimuli: goal 0.34 (2D), false and true belief 0.47 and
0.70 (2D), 0.41 and 0.63 (3D).

\paragraph{Neither rescoring nor test-time adaptation recovers goals.}
Four zero-training rescorings of prediction error (restricting to the agent's spatial region,
isolating error unexplained by visible motion, scoring distant horizons, and scoring only the final
state) leave both AGENT tests unsupported (P1 0.45--0.53). Adapting the predictor via per-trial
LoRA on each trial's familiarization clips likewise fails on both goals and efficiency (0.43 [0.33,
0.53] each), lowering familiarization loss by only 1.9\% and adapting mainly to scene appearance.

\section{Mechanism: Knowing Without Expecting}
\label{sec:mechanism}

Either V-JEPA~2 fails to represent goals and beliefs, or it represents them without predicting with
them. We trace both variables from the encoder, through the predictor, to decoded behavior.

\paragraph{The frozen encoder represents belief and goal.}
We probe frozen features on randomized-timeline belief videos (on fixed timelines, even a random
encoder reads belief from frame position). On conflict items, a true-location reader scores 0 and
an original-location reader scores about 0.67. With 200 training videos, ViT-H decodes belief at
0.78 versus 0.48 for a random encoder (ViT-L: 0.71, just under our 0.75 threshold; 0.83 at 400
videos; Appendix~\ref{app:more}). On standard false- and true-belief stimuli, a linear readout of
pooled ViT-H features reaches 1.00 in 2D and 3D, versus chance for random encoders or pixels. Goals
are also decodable (ViT-H 0.767 [0.703, 0.820] on the hardest subset; controls 0.48--0.50).
VideoMAE (0.78) and V-JEPA~1 (0.76) encode belief too, whereas the image model DINOv2 fails even
on true location (0.52), pointing to temporal video pretraining.

\paragraph{Belief survives into the predictor's own output.}
Unlike occluded-object loss \citep{xie2026tracking}, belief information is not erased inside the
predictor. Belief is linearly decodable from the encoder tokens entering the predictor (ViT-L 0.94,
ViT-H 0.95) and stays nearly as decodable across every predictor layer through to its output tokens
(0.89 and 0.93; Figure~\ref{fig:mechanism}a; drop not significant; goal decodability similarly
retains 0.71 [0.64, 0.76] at the ViT-H output). Interventions confirm partial transmission: writing
the belief direction into the predictor's input transfers 41--47\% of the input shift to an output
belief probe (ViT-L 0.47 [0.37, 0.58], ViT-H 0.41 [0.35, 0.48]), exceeding an equal-norm
true-location direction (ViT-H 0.21; difference $+0.20$ [0.13, 0.28]). The goal direction likewise
transfers at 0.45 [0.28, 0.69] (ViT-H). The predictor thus passes part of the belief and goal
signal through its layers into its predicted tokens.

\paragraph{Yet predicted behavior ignores belief and follows visible motion.}
Carrying a variable into output tokens does not mean conditioning dynamics on it. Using one shared
linear search decoder fit on encoder features of real search segments, three measures agree:
(1)~on held-out belief videos, the pretrained predictor's decoded search differs across beliefs by
0.03 launch units (one unit is the shift when the context shows initial search steps), versus 3.47
for a belief-trained predictor (Section~\ref{sec:learn});
(2)~on 400 minimal pairs differing only in whether the agent saw the move
(Figure~\ref{fig:stimuli}b,c), decoded search shifts by $-0.009$ [$-0.013$, $-0.005$] decoded units
(toward belief in 42\% of pairs), versus $+0.54$ ($\Btwo$, 89\%) and $+2.32$ ($\Bthree$, 100\%;
Figure~\ref{fig:mechanism}b), while a post-event encoder probe hits 0.97 on those same videos; and
(3)~surprise is at chance when belief and reality conflict (ViT-L 0.50, ViT-H 0.48).

Instead, predictions follow visible motion. Writing the launch direction (pooled encoder features
of initial search steps, right minus left) into the predictor's input shifts predicted search by
0.46--0.66 launch units. Belief and goal directions shift it by 0.012--0.019 ($\le 0.057$ at triple
strength, within our $\pm 0.10$ inertness bound), and controls (most recent route, true location)
are likewise inert ($\le 0.099$). The predictor follows visible motion rather than being
selectively blind to minds.

\begin{figure*}[t]
  \centering
  \includegraphics[width=.96\linewidth]{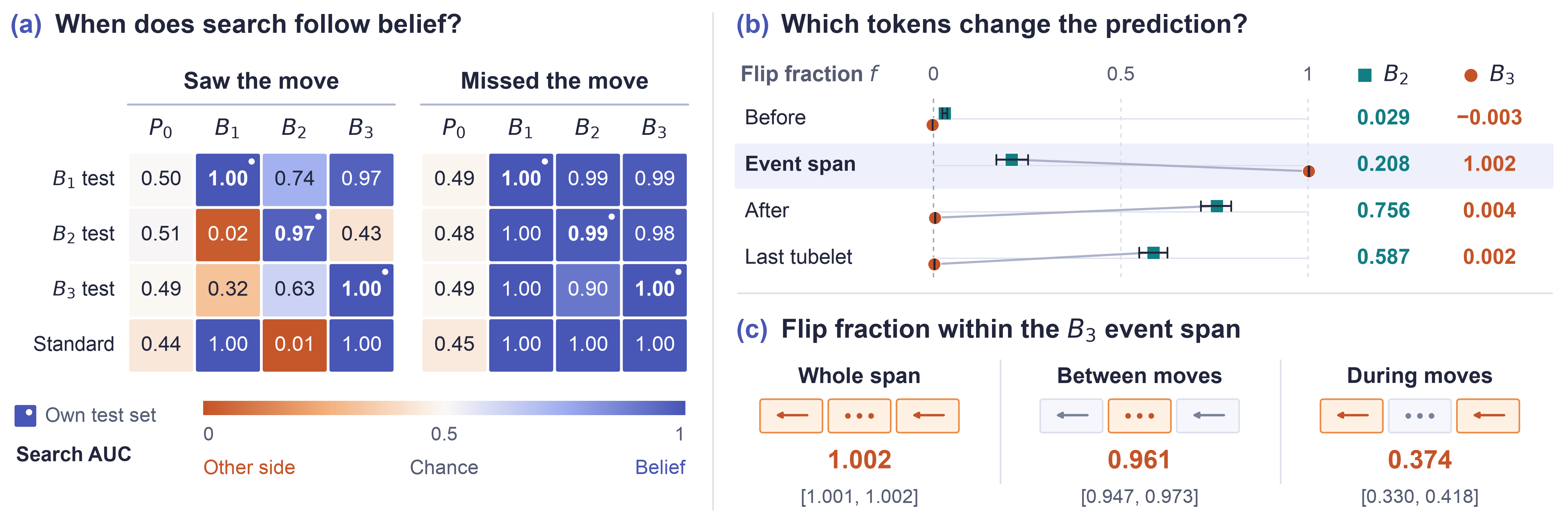}
  \caption{\textbf{Generalization and patching.}
  \textbf{(a)}~White dots mark in-distribution tests. Standard stimuli test true (saw) and false (missed) belief.
  \textbf{(b)}~Flip fractions measure the effect of patching on separate sets of 400 pairs.
  \textbf{(c)}~Orange marks patched segments. Bootstrap intervals for event and post-event patches are 98.33\% ($\Btwo$)
  or 97.5\% ($\Bthree$). The during-moves interval is 97.5\%. All others are 95\%.}
  \label{fig:learn}
\end{figure*}

\paragraph{Positive-control calibration of causal steering.}
A predictor can use a variable through localized token pathways that pooled linear steering fails
to excite. Applied to $\Bone$, which genuinely acts on belief (3.47 launch units of natural shift),
identical belief steering moves behavior by just 0.042 launch units ($\approx 1\%$ of its natural
shift); similarly, steering the omniscient predictor $\Om$ along the pooled true-location direction
moves behavior by only 0.099 launch units against a natural shift of 5.34 ($<2\%$). Uncalibrated
pooled steering therefore severely underestimates causal use, which is why our claim of non-use
rests on behavioral minimal pairs rather than steering nulls alone.

\section{Learning to Expect: Shortcuts and the Update Asymmetry}
\label{sec:learn}

\paragraph{The predictor can learn to use belief.}
Does V-JEPA~2 fail from predictor capacity, or because pretraining never rewarded belief? Freezing
the encoder, we fine-tune all 22M parameters of the ViT-L predictor with V-JEPA's native L1 loss on
2,000 randomized-timeline belief videos ending in a search (Appendix~\ref{app:impl}), balanced
across four strata so only belief succeeds on all four: belief, true, and original locations agree;
seen move (belief = true); missed move (belief = original); or belief differs from both. In $\Bone$
the agent searches by belief; in an omniscient control ($\Om$), at the true location. On conflict
items, $\Bone$ reaches AUC 0.999 [0.997, 1.00] and 1.00 on fixed FB/TB (vs.\ $\Pz$ 0.49, $\Om$
0.00). Thus the predictor architecture and L1 objective suffice to support belief-based prediction.

\paragraph{Removing timing shortcuts.}
High in-distribution accuracy does not guarantee a general rule. Testing $\Bone$ shows a timing
cue: waiting 4--10 extra frames after a seen move drops $\Bone$ to 0.06--0.49 (post hoc). Padding
seen moves to match unseen durations ($\Btwo$) solves its distribution (0.986) but adopts another
cue (likely whether the agent moved just before the ball shift), dropping to 0.737 on $\Bone$'s
seen moves and 0.006 on fixed true-belief stimuli. $\Bthree$ removes both cues via equal-length
home and away segments in random order, leaving agent presence during the move as the sole signal.
$\Bthree$ is near ceiling in distribution and passes five of six robustness tests, including fixed
FB and TB (1.000 each), yet still fails on $\Btwo$-timed seen moves (0.428 [0.365, 0.490]).

\paragraph{The update asymmetry.}
All three predictors share the same asymmetry (Figure~\ref{fig:learn}a). Whenever the agent
\emph{missed} the move, every predictor generalizes across every test (AUC $>0.90$ in all cells).
All failures occur when the agent \emph{saw} the move under unfamiliar timing ($\Bone$ 0.02--0.32,
$\Btwo$ 0.006--0.74, $\Bthree$ 0.43). Fine-tuning induces default belief retention, while belief
updating stays bound to training timing templates.

\paragraph{Removing shortcuts shifts where the predictor reads.}
Activation patching on each model's own minimal pairs (differing in pair structure across
distributions) locates where it reads belief (Figure~\ref{fig:learn}b,c). For paired videos $S$
(saw) and $U$ (missed), we run the predictor on $S$'s tokens with one segment copied from $U$,
decode search $h$, and report flip fraction $f = \mathbb{E}[s\,(\mathrm{dec}(h) - \mathrm{dec}(S))]
/ \mathbb{E}[s\,\Delta]$, where $\Delta = \mathrm{dec}(U) - \mathrm{dec}(S)$ and $s$ signs the
belief change ($f = 1$: full shift). $\Btwo$ reads largely \emph{after} the event (0.756), mostly
from the final tubelet (0.587), using history that the bidirectional encoder already folded into
late tokens. Removing temporal shortcuts in $\Bthree$ (which follows belief on all 400 pairs) moves
reading into the event span: copying it flips 1.002 [1.001, 1.002], whereas copying everything
after flips 0.004 [0.003, 0.005], even though a linear probe still reads belief from those
post-event tokens at 0.97. Within the event span, pixel-identical tubelets \emph{between} moves
(differing only via bidirectional encoder attention) flip 0.961 [0.947, 0.973], versus 0.374
[0.330, 0.418] for move tubelets. Without those shortcuts, the predictor reads contextualized
event-period tokens instead of a late summary or raw move pixels (Appendix~\ref{app:window} details
the window addendum).

\begin{table*}[t]
  \centering
  \caption{External validity via a GRU readout on frozen V-JEPA~2 ViT-L features vs.\ the better of
  pixel and random-encoder controls (95\% CIs). BDIQA: false-belief attribution (198 rendered
  videos, chance 0.5). BOSS: per-frame belief (240 real videos, 27 classes, majority 0.13); 5-fold
  CV. AGENT: displacement readout (220 test pairs). DINOv2: DINOv2-L. $^{\dagger}$CV replication
  after initial ViT-H run missed margin.}
  \label{tab:readout}
  \small
  \begin{tabular}{lcccl}
    \toprule
    & V-JEPA~2 & Best control & Difference & DINOv2 \\
    \midrule
    BDIQA & \textbf{0.876} [0.83, 0.93] & 0.624 & \textbf{$+$0.25} [0.17, 0.32] & 0.828 \\
    BOSS, all frames$^{\dagger}$ & \textbf{0.485} & 0.125 & \textbf{$+$0.36} [0.31, 0.41] & 0.420 \\
    BOSS, beliefs differ$^{\dagger}$ & \textbf{0.373} & 0.111 & \textbf{$+$0.26} [0.21, 0.31] & 0.313 \\
    AGENT & \textbf{0.800} [0.75, 0.85] & 0.732 & $+$0.07 [0.00, 0.11] & -- \\
    \bottomrule
  \end{tabular}
\end{table*}

\section{External Validity on Realistic Benchmarks}
\label{sec:readout}

To test whether the ``knowing'' half of \emph{knowing without expecting} extends beyond synthetic
shapes, we train a lightweight GRU readout on frozen V-JEPA~2 ViT-L features across three realistic
or human-validated benchmarks (Table~\ref{tab:readout}). On BDIQA \citep{mao2024bdiqa} (rendered
household scenes), the readout identifies who holds a false belief at 0.876 [0.83, 0.93], $+0.25$
[0.17, 0.32] over the best control. On BOSS \citep{duan2022boss} (real human videos), our initial
ViT-H evaluation fell just short of the $+0.10$ margin ($+0.097$ overall; Appendix~\ref{app:prereg}),
whereas a 5-fold CV replication with ViT-L (chosen after that run) beats controls by $+0.36$ [0.31,
0.41] overall and $+0.26$ [0.21, 0.31] when beliefs differ (a within-BOSS replication). On AGENT,
a displacement readout improves $+0.31$ [0.23, 0.40] over the zero-shot predictor (0.800 vs.\ 0.49),
though its margin over a random-encoder readout ($+0.07$ [0.00, 0.11]) includes zero.

However, other video encoders (VideoMAE-L 0.773 on BDIQA, $+0.15$ on BOSS; V-JEPA~1 0.852 on
BDIQA, $+0.13$ overall on BOSS) and frame-by-frame DINOv2-B/L/g features (0.803--0.836 on BDIQA;
0.412--0.421 on BOSS, with no scale trend; Appendix~\ref{app:more}) also succeed on these
benchmarks, whereas DINOv2 fails completely on our randomized-timeline belief probe, unable even to
decode true ball location (0.52; Section~\ref{sec:mechanism}). Realistic video benchmarks thus
confirm that frozen V-JEPA~2 encoders retain belief-relevant cues beyond synthetic shapes, while
showing that static-cue-rich benchmarks do not by themselves isolate temporal video pretraining;
randomized-timeline minimal pairs are needed for that test.

\section{Discussion and Conclusion}
\label{sec:discussion}

\paragraph{Evaluating world models: decodability is not expectation.}
Had we evaluated V-JEPA~2 solely by probing its frozen encoder, the field's standard practice, we
would have credited it with an understanding of agents' beliefs that its predictions do not show.
Even probing the predictor's own output tokens misleads: belief remains 89--93\% linearly decodable
there, yet predicted search shifts by only 0.4\%. Carrying a variable into output tokens does not
mean conditioning dynamics on it. At the same time, uncalibrated pooled steering moves belief- and
location-using predictors ($\Bone, \Om$) by $<2\%$ of their natural shifts, so linear intervention
nulls can severely underestimate causal use. Raw VoE surprise is also easily swamped by directional
and center-of-frame biases (up to 100\% leftward preference; 54-px shifts flipping efficiency AUC
from 0.16 to 0.88), and on fixed timelines even a randomly initialized encoder yields 1.00 belief
probe accuracy from frame timing alone. Three evaluation practices follow: test expectations
directly on predicted behavior rather than latent probes, use mirror-balanced minimal pairs with
side-controlled metrics, and calibrate causal interventions against a positive control known to use
the variable so that localized token circuits are not mistaken for inertness.

\paragraph{Building world models: why knowing and expecting diverge.}
Pretraining on natural video leaves a clear split in V-JEPA~2: a bidirectional encoder that tracks
contextual history (including whether an agent saw an event), paired with a predictor that
extrapolates visible motion. Because predictor-only L1 fine-tuning restores belief-guided search,
similar to predictor-only recovery of occluded objects \citep{xie2026tracking}, the limit lies in
what pretraining rewards rather than predictor capacity; on natural clips, kinematic extrapolation
may already minimize average L1 error without mentalizing (untested). Still, the \emph{update
asymmetry} shows the limit of narrow fine-tuning: across three deconfounded distributions,
predictors generalized belief persistence (missed moves, AUC $>0.90$) while binding belief
updating (seen moves) to training timing templates, whereas $\Om$ tracked true location at 1.00
across wait shifts. Children show the reverse order, passing true- before false-belief tests
\citep{wellman2001metaanalysis}, whereas our failures trace to timing shortcuts ($\Bone, \Bthree$
hit 1.00 on standard true-belief pairs). Robust belief updates likely require richer temporal
diversity or losses focused on where beliefs and motion diverge.

\paragraph{Limitations.}
Our predictor claims concern the V-JEPA family (V-JEPA~2 ViT-L/-H/-g, V-JEPA~1 ViT-L), not all
world models. Our synthetic stimuli lack human ratings; surprise also ignores goals on human-rated
AGENT clips (Section~\ref{sec:diagnosis}), though AGENT has no belief trials and our
\citet{onishi2005fifteen}-style scenes are unrated. Linear pooled probes and steering (balancing
belief only for true location) bound steering inertness to $\pm 10\%$ of a launch unit and
pretrained shifts to $\approx 3\%$. Finally, fine-tuned predictors sit at ceiling on subsampled
synthetic clips, and BOSS rests on a CV replication after ViT-H missed its margin.

\paragraph{Conclusion.}
Across 32 preregistered experiments, V-JEPA~2 encodes an agent's belief in its frozen encoder and
predictor outputs, yet predicts by visible motion rather than belief (\emph{knowing without
expecting}). Fine-tuning the predictor alone restores belief-guided search but leaves belief
updating tied to training timing (\emph{update asymmetry}). For latent world models, feature
decodability is no substitute for testing what predictions actually expect.

\section*{Impact Statement}
This paper presents work whose goal is to advance the field of Machine Learning. There are many
potential societal consequences of our work, none which we feel must be specifically highlighted
here.

\section*{AI Use Statement}
We used Claude Opus~5.5 (Anthropic) primarily to help write the code for our experiments, edit
the manuscript for clarity, and search for relevant literature. We take full responsibility
for the content of this paper.

\bibliography{main}

\newpage
\appendix
\onecolumn

\section{Implementation Details}
\label{app:impl}
\paragraph{Models and preprocessing.} We use the Hugging Face releases of V-JEPA~2 (ViT-L, -H and -g,
64-frame pretraining, 256 pixels). Frames are resized so that the short edge is 292 pixels, center-cropped
to 256 and normalized with ImageNet statistics, following the checkpoints' preprocessing
configuration. Each tubelet of $2 \times 16 \times 16$ pixels becomes one token, so every two frames
yield 256 tokens. Frames of AGENT, BOSS and BDIQA are resized whole to $256 \times 256$ instead, so that
objects at the edges stay in view (for BOSS, each half of the frame, showing one participant, is
resized separately).

\paragraph{Mask token.} Each released predictor has ten mask tokens, of which only token 0 was
trained: tokens 1--9 are exactly zero in all three checkpoints (token 0 has norm 0.77, 0.67 and
0.71 for ViT-L, -H and -g). The Hugging Face implementation (we checked version 5.22.1) uses token 1
by default. We use token 0 throughout.

\paragraph{Surprise.} The context is the frames before the breaking point, rounded down to an even
number. It is encoded on its own; the predictor fills in the tokens of all later frames; surprise is
the mean L1 distance between these predictions and the layer-normalized tokens of the encoder run on
the whole clip. Matched stimuli (at most 52 frames) are scored at full frame rate as one clip.
VideoMAE \citep{tong2022videomae} takes 16 frames, so we sample 16 frames evenly, mask every tubelet
that starts at or after the breaking point, and take the reconstruction error of its pretraining
decoder on these tubelets (mean squared error against patch-normalized pixels, its pretraining
loss).

\paragraph{IntPhys.} The development set has 3 blocks of 30 scenes, each with two matched pairs of a
possible and an impossible movie (180 pairs). We first chose a protocol for ViT-L on the first 10
scenes of each block (60 pairs), scoring a movie by its maximum surprise over sliding clips. Short
windows (2 predicted frames, or 16-frame clips with 2--8 context frames, at every second or fourth
frame) gave 0.43--0.62; 48-frame clips with 12 context frames at every second frame gave 0.72 (0.63
and 0.47 with 24 and 36 context frames). ViT-H, run once with this protocol on the same 60 pairs,
gave 0.90. Both numbers are optimistic because the protocol was selected on these pairs, and only the
ViT-H number is reported in the main text. The ViT-L value
in Section~\ref{sec:diagnosis} is the preregistered gate of our AGENT protocol on all 180 pairs (0.667
[0.611, 0.722]; E6 in Table~\ref{tab:prereg}). For V-JEPA~1 we follow
\citet{garrido2025intuitive}: every second frame, frames resized to 224, 16-frame windows with stride
2, the minimum surprise over 2--10 context frames in each window, averaged over windows (0.806
[0.744, 0.861]; this aggregation was chosen after an initial run, E9 and E10).

\paragraph{AGENT.} Videos (35 fps) are sampled at every fifth frame. Each window has an 8-frame
prefix, 12 context frames and 36 predicted frames of the test video; windows slide by 6 frames over
the test video, and a video's score is its maximum surprise. The prefix holds 8 frames of the
familiarization videos (FAM) or the first test frame repeated 8 times (NOFAM). Following the
definitions of \citet{shu2021agent}, P1 uses types 2.1--3.2 without familiarization (220 trials) and
P2 uses types 1.1, 1.3 and 4.1 with it (120 trials). The pixel controls are the frame difference and
the error of linear motion extrapolation on the predicted frames, and the video length.

\paragraph{Probes and decoders.} Probe features pool the encoder's tokens: the last tubelet's tokens
averaged on a $2 \times 2$ grid, plus the mean of all tokens ($5 \times D$ dimensions). All probes
and decoders are ridge regressions on standardized features, with the penalty chosen from
$\{0.1, 1, 10, 100, 1000\}$ by 4-fold cross-validation within the training folds, and are evaluated
out of fold (5 folds by item; the probe of E12 instead uses 20 random splits per
training-set size). The search decoder is trained on the encoder's tokens of the two real
futures of each training item, labeled by the side the agent walks to ($\pm 1$), and applied to the
predictor's layer-normalized outputs. A decoded unit is one unit of this decoder's output, so the two
real futures of an item differ by about 2. A launch unit is the difference in decoder output between
right and left searches when the context already contains the first four frames of the search.

\paragraph{Steering.} Directions are cross-fitted class-mean differences of the pooled features
(belief or goal side, averaged over the levels of the control variable), estimated on the other
four folds. To write a direction $\delta$, we add one offset to every context token and a further
offset to the tokens of each cell of the last tubelet's grid, solved so that the pooled features move
by exactly $\delta$. Two versions, $x \pm \tfrac{\alpha}{2}\delta$ with $\alpha \in \{1, 3\}$, give the
behavioral effect $E$ (difference in decoded search, in launch units) and the transmission $T$
(difference in an output probe, relative to its natural class separation). Experiment E16
estimates directions and readouts on disjoint samples; the main text reports its values.

\paragraph{Patching.} The two videos of a minimal pair share every random draw of the generator
except when the ball is moved, and both are sampled at every second frame. We run the predictor on
the encoder tokens of $S$ with the tokens of chosen tubelets (all 256 tokens of each) taken from $U$.

\paragraph{Fine-tuning.} The videos are sampled at every second frame, with contexts of up to 64
($\Bone$, $\Om$) or 80 ($\Btwo$, $\Bthree$) frames before sampling. The loss is the L1 distance between the predictions and the layer-normalized
encoder tokens of the frames after the breaking point, as for surprise. Each distribution has 2,000
training, 200 validation and 1,000 test videos. We use AdamW (weight decay 0.04) with gradients
accumulated over 8 videos and clipped at norm 1.0, 10 warm-up updates and cosine decay to 0.1 of the
peak, for at most 3 epochs. The learning rate was chosen for $\Bone$ among $10^{-5}$, $3 \times
10^{-5}$ and $10^{-4}$ by validation loss after half an epoch ($10^{-4}$ was selected) and kept for
$\Om$, $\Btwo$ and $\Bthree$. Validation loss was computed every 1,000 videos, with early stopping
after two evaluations without improvement; no run stopped early. The pretrained predictor is scored
with the same frame sampling, so its values in Section~\ref{sec:learn} differ slightly from
Table~\ref{tab:diagnosis}.

\paragraph{Test-time adaptation.} LoRA with rank 4 and $\alpha = 8$ on the query, key, value and
output projections of all 12 predictor layers (147,456 parameters), 30 Adam steps per trial on that
trial's familiarization windows, reset after each trial. The learning rate ($3 \times 10^{-4}$, from
$3 \times 10^{-4}$, $10^{-3}$ and $3 \times 10^{-3}$) was chosen on AGENT validation trials.

\paragraph{Readouts.} For BOSS and BDIQA, features are computed at every 24th (BOSS) or 16th (BDIQA)
frame and at the last frame, each from the 16-frame window that ends there (stride 4 or 2), so that
they depend only on the past. They are pooled as above, standardized and reduced to 128 dimensions by
PCA fitted on the training videos. A one-layer GRU with 64 hidden units runs causally over time and
outputs each person's belief (BOSS, 27 classes) or who holds a false belief (BDIQA, at the last
step). We train with Adam (learning rate $3 \times 10^{-3}$, weight decay $10^{-4}$, 16 videos per
batch, at most 400 epochs, early stopping after 60) and average 5 seeds. The controls use the same
head on a random-weight ViT-L or on $16 \times 16$ pixel thumbnails. On AGENT, a GRU with 128 hidden
units reads PCA-reduced features of 8-frame causal windows every 0.57\,s together with the agent's
position, and predicts its displacement 0.57\,s and 1.14\,s ahead. It is trained on the 1,920 training
trials, which contain only expected videos; a test video's surprise is its maximum prediction error.

\paragraph{Intervals.} Intervals are percentile bootstrap intervals over items (pairs, trials or
videos), resampling scenes as clusters for IntPhys and BDIQA, with 1,000 resamples in the early
experiments and 10,000 later. An experiment with $k$ primary tests uses $1 - 0.05/k$ intervals.

\paragraph{Compute.} All computations ran on one Apple M4 machine with 32\,GB of memory (PyTorch,
MPS backend). Fine-tuning one predictor took 3.5--7 hours; the longest experiments (test-time
adaptation, and the predictor-locus analysis) took about 17 hours each.

\section{Position and Direction Biases of Surprise}
\label{app:bias}
Surprise depends on where and in which direction things move, whatever was expected. We found this
in our initial matched stimuli (V-JEPA~2 ViT-L, 2D; E2 in Table~\ref{tab:prereg}).

\paragraph{Direction.} Within a pair, the video in which the agent moves left was the more
surprising one in 100\% of \emph{No fam.} pairs, 93\% of false- and of true-belief pairs, 73\% of
\emph{Goal (varied)} pairs, and 54--61\% of goal, efficiency and helping pairs (post hoc, from the saved
scores). Because every scene appears in both orientations, such a bias does not favor either
outcome, but it adds variance to pairwise accuracy and can hide or mimic an effect. The
side-controlled AUC compares only videos in which the agent makes the same movement, so a bias that
depends on the movement alone cancels. We use it in every later analysis.

\paragraph{Position.} In the efficiency paradigm \citep{gergely1995taking}, a wall with two gaps
separates the agent from its goal, and the expected path heads for the gap on the shorter route. Two
layouts are mixed so that the heading does not give the answer: in one, the efficient gap is the one
closer to straight ahead; in the other, it needs the larger turn. ViT-L was strongly reversed in both
layouts (AUC 0.22 and 0.04). Two registered diagnoses ruled out the goal and the agent: without the
goal object the reversal grew (0.07), and with a plain ball in place of the agent it remained (0.16).
In both layouts the efficient gap lies closer to the center of the frame than the other gap, by
about 54 pixels on average (of 256). A third registered variant shifted each scene so that the inefficient gap was the one near
the center; AUC rose to 0.88 (1.00 and 0.69 in the two layouts). Motion toward the center of the
frame is thus more surprising, independent of efficiency. We excluded the efficiency paradigm from
later experiments and balanced positions in later stimuli.

\section{Additional Results}
\label{app:more}

\paragraph{AGENT.} With familiarization balanced, P2 is 0.44, and the difference between familiarized
and unfamiliarized trials is $-0.03$ [$-0.13$, 0.07]. For P3, $\Delta = -0.01$ [$-0.07$, 0.07]. On the
49 trials where linear extrapolation points the wrong way, surprise still follows it (accuracy 0.29,
and 0.14--0.35 under the three rescorings reported on these trials).

\paragraph{Probes.} ViT-L reads belief at 0.71 with 200 training videos, below the registered 0.75,
so by our rule it does not pass the threshold. With 400 videos, ViT-L reaches 0.83 and ViT-H 0.87
(descriptive). The goal probe gives 0.740 for ViT-L, 0.01 below its threshold, so our goal claims use ViT-H only.

\paragraph{Readout on other encoders.} BDIQA: VideoMAE-L 0.773 ($+0.15$ [0.06, 0.23] over the best
control), V-JEPA~1 0.852 ($+0.23$ [0.12, 0.31]), DINOv2-B/L/g 0.803/0.828/0.836; all succeed. BOSS
(all frames): VideoMAE-L 0.270 ($+0.15$ [0.10, 0.19]; beliefs differ: $+0.11$ [0.06, 0.16]), V-JEPA~1
0.251 ($+0.13$ [0.09, 0.16]; beliefs differ: $+0.08$ [0.03, 0.12], below the 0.10 threshold),
DINOv2-B/L/g 0.421/0.420/0.412. ViT-L is ahead of ViT-H on BOSS ($+0.21$ [0.17, 0.26]) but not on BDIQA
($+0.04$ [$-0.04$, 0.12]). In the initial BOSS ViT-H evaluation, the interval for the subset where beliefs
differ also included 0.

\section{Patching Addendum: The Event Window}
\label{app:window}
Experiment E22 (Table~\ref{tab:prereg}) defines the event window of a minimal pair as the span
from the first to the last frame in which the two videos differ. In these pairs the span covers the
move the agent saw, its absence and the move it missed. Our initial script reused the segmentation of the three
earlier patching runs, which puts into the window only the tubelets whose pixels differ. Pixels differ
only while the ball moves, so the tubelets between the two moves (a median of 2 per pair, and at least
one in 399 of the 400 pairs) belonged to no segment. They were copied only in the full-context
condition and in the per-tubelet sweep. The smoke test reported the resulting window sizes, and we did
not notice the discrepancy.

We noticed it after the main run, because copying the window flipped 0.374 of the effect while
copying the whole context flipped 1.0, and the segments summed to about 0.37. Before computing the
registered window, we wrote an addendum that fixed the analysis: recompute the window by its written
definition, apply the registered rule to it, and report the script's window alongside. At that point we
had seen all results of the main run and an exploratory split of the per-tubelet sweep (one tubelet
between the moves flips 0.53 on average, one tubelet in which the ball moves 0.03).

By the registered definition, copying the window flips 1.002 [1.001, 1.002] and copying everything
after it flips 0.004 [0.003, 0.005] (97.5\% intervals), so the registered verdict is that $\Bthree$
reads the event. With the narrower window the fraction is 0.374 [0.330, 0.418]; because the lower bound
for the tokens after the window (0.0033) exceeds 0, the script's rule returns ``reads both'', which
reflects the window alone. Copying only the tubelets between the moves (2.1 on average) flips 0.961
[0.947, 0.973]; this condition was defined after we had seen the narrower window. Outputs without
patching reproduced the main run exactly. The three earlier patching runs are unaffected, because in
their pairs the frames that differ form one contiguous block.

The window includes tubelets with identical pixels whose tokens differ through the encoder's
bidirectional attention. We therefore state the result as reading encoder tokens of the event
period, not the pixels of the move.

\section{Complete Preregistered Experiment Ledger}
\label{app:prereg}
Table~\ref{tab:prereg} reports all 32 preregistered experiments in full, grouped by the paper
section they inform and ordered chronologically within each group. Before computing any results,
each protocol fixed its research question, dataset, decision thresholds, and confidence intervals
(95\%, or Bonferroni-corrected across multiple primary tests); smoke tests checked only tensor
shapes, runtime, and decision logic on planted data. Rules are abridged below, with AUC denoting
side-controlled AUC and ``acc.'' denoting pairwise accuracy. $\dagger$~marks a follow-up whose
design depended on a prior outcome; $\ddagger$~marks a procedural deviation from the written
protocol; analyses not pre-specified are labeled post hoc throughout the paper. Full protocol
documents are included in the supplementary material.

We include every failed gate, invalidated control, and null
result: validation gates failed in E5 and E9; premises failed in E19 and the patching test of E21;
a post-hoc random-encoder control invalidated E11; rule or protocol design flaws occurred in E9,
E13 (H3), and E20 (T2), which we report as run rather than re-scoring; the BIB pilot (E1) and
readout experiments E24--E26, E29, E30, and part of E32 did not meet their criteria; and ViT-L fell
just short of the pre-specified thresholds in E12 and E14.

{\footnotesize
\setlength{\tabcolsep}{4pt}
\renewcommand{\arraystretch}{1.05}
\begin{longtable}{@{}>{\raggedright\arraybackslash}p{0.16\linewidth}
                   >{\raggedright\arraybackslash}p{0.32\linewidth}
                   >{\raggedright\arraybackslash}p{0.27\linewidth}
                   >{\raggedright\arraybackslash}p{0.20\linewidth}@{}}
\caption{Complete ledger of all 32 preregistered experiments (E1--E32). Q: question; R: pre-specified decision rule (abridged).}
\label{tab:prereg}\\
\toprule
Experiment & Question and rule & Result & Verdict \\
\midrule
\endfirsthead
\multicolumn{4}{@{}l}{\textit{Table~\ref{tab:prereg}, continued}}\\
\toprule
Experiment & Question and rule & Result & Verdict \\
\midrule
\endhead
\bottomrule
\endlastfoot
\multicolumn{4}{@{}l}{\textit{A. Premises and zero-shot diagnosis (Section~\ref{sec:diagnosis})}}\\[2pt]
\textbf{E1} BIB pilot &
Q: zero-shot surprise of ViT-L on BIB test trials (8 subtasks, 30 pairs each). R: single-trial tasks
$\geq 0.65$ acc.; familiarization tasks within 0.40--0.60. &
0.47 and 0.54. &
Not met (at chance). Post-hoc confounds motivated matched stimuli; not used as evidence. \\[2.5pt]
\textbf{E2} 2D matched VoE &
Q: goal and belief VoE on matched 2D stimuli (ViT-L, 100 pairs each), plus addenda for Goal
(varied), efficiency, helping, and efficiency controls. R (acc.): No fam.\ 0.40--0.60; Goal
$\geq 0.65$; FB and TB $\geq 0.65$; addenda by AUC. &
No fam.\ 0.54; Goal 0.09; FB 0.48, TB 0.56. Goal (varied) AUC 0.67 (agree), 0.41 (conflict).
Efficiency 0.22 / 0.04; no goal 0.07; plain ball 0.16; shifted 0.88. Helping 0.53. &
Premise met; goal reversed, no belief effect. Efficiency reversal traced to center bias (App.~\ref{app:bias}). \\[2.5pt]
\textbf{E3} Scale, 2D/3D, VideoMAE &
Q: sensitivity to scale (V-JEPA~2 L/H/g), rendering (2D/3D), or model (VideoMAE B/L). R: No fam.\
AUC 0.4--0.6; change if Goal $\geq 0.6$, or FB and TB both $\geq 0.6$. &
Table~\ref{tab:diagnosis}. ViT-g 2D fails baseline check (0.64). Interpretable V-JEPA~2: Goal
0.09--0.37, FB 0.35--0.46; VideoMAE 0.44--0.54. &
No change in any interpretable cell (Section~\ref{sec:diagnosis}). \\[2.5pt]
\textbf{E4} AGENT (12-frame) &
Q: zero-shot surprise on AGENT (ViT-L, 480 trials, 12 predicted frames). R: P1 acc.\ $\geq 0.60$ and
$\geq$ pixel control $+0.05$; P2 $\geq 0.60$ and $+0.05$ over no fam.; P3 $\Delta \geq 0.05$. &
P1 0.49 (controls up to 0.76); P2 0.50, $+0.01$; P3 $\Delta = +0.01$. &
None supported; protocol invalidated by E5. \\[2.5pt]
\textbf{E5} AGENT gate check &
Q: does the E4 protocol detect physical violations on IntPhys dev (180 pairs)? R: valid if acc.\
$\geq 0.65$ (48-frame reference $\geq 0.60$). &
0.60 [0.53, 0.67]; reference 0.70. &
Gate failed: 12-frame protocol invalid. \\[2.5pt]
\textbf{E6} AGENT (36-frame) &
Q: E4 with a 36-frame prediction window, gated on IntPhys. R: gate $\geq 0.65$ (lower bound $> 0.5$);
then P1--P3 as in E4. &
Gate 0.667 [0.611, 0.722]. P1 0.49 (pixel controls 0.74--0.78); P2 0.44, $-0.03$; P3
$\Delta = -0.01$. &
Gate passed narrowly; P1--P3 not supported (Section~\ref{sec:diagnosis}, App.~\ref{app:more}). \\[2.5pt]
\textbf{E7} Rescoring &
Q: do four zero-training rescorings (agent region, motion-residual, far horizon, end state) recover
P1 or P2? R: as E6; eight Bonferroni-corrected tests. &
P1 0.45--0.53; P2 0.49--0.59, familiarization gain $-0.02$ to $+0.06$. &
All eight not supported (Section~\ref{sec:diagnosis}). \\[2.5pt]
\textbf{E8} LoRA TTA &
Q: does per-trial LoRA adaptation on familiarization recover goals (T1) or efficiency (T2)? R:
validation premise $\geq 0.60$; T1/T2 acc.\ $\geq 0.60$ and $\geq$ control $+0.05$. &
Premise 0.73; T1 0.43; T2 0.43. &
Premise met; T1, T2 not supported (Section~\ref{sec:diagnosis}). \\[2.5pt]
\textbf{E9} V-JEPA~1 (initial) &
Q: IntPhys gate and psychology suite for V-JEPA~1 ViT-L. R: gate $\geq 0.65$ (max surprise, best of
four settings); psychology as E3. &
Gate 0.62. &
Gate failed; psychology descriptive only (two protocol flaws recorded). \\[2.5pt]
\textbf{E10} V-JEPA~1 (Garrido)$^\dagger$ &
Q: V-JEPA~1 under the average-surprise protocol of \citet{garrido2025intuitive}. R: gate $\geq 0.65$
(metric chosen after E9); psychology as E3 under two protocols. &
Gate 0.806 [0.744, 0.861]. Goal 0.34--0.51, FB 0.41--0.51; premises met. &
Dissociation replicates under both protocols (Section~\ref{sec:diagnosis}). \\[2.5pt]
\midrule
\multicolumn{4}{@{}l}{\textit{B. Encoder representations and predictor mechanism (Section~\ref{sec:mechanism})}}\\[2pt]
\textbf{E11} Fixed-timeline probes &
Q: do frozen ViT-L/H features encode belief and goal (fixed timelines)? R: probe $\geq 0.65$, pixel
and shuffled-label controls $\leq 0.6$. &
All probes 1.00; pixel probe reads goal (1.00). Post hoc: random encoder also reads belief (1.00). &
Invalidated by post-hoc random-encoder control; not used. \\[2.5pt]
\textbf{E12} Randomized belief probe &
Q: belief probe with randomized timelines (600 videos). R: at 200 training videos, conflict-item
acc.\ $\geq 0.75$ and $\geq$ random $+0.10$; premise location $\geq 0.75$. &
ViT-H 0.78 ($+0.30$); ViT-L 0.71 ($+0.23$); location 0.92 / 0.88. &
ViT-H passes; ViT-L below 0.75 rule (0.83 at 400 videos, descriptive; Sec.~\ref{sec:mechanism}, App.~\ref{app:more}). \\[2.5pt]
\textbf{E13} Belief locus &
Q: where is belief lost in the predictor (ViT-L/H; 283 conflict items)? R: H1 entry $\geq 0.75$ and
$\geq$ random $+0.15$; H2 lost if drop $\geq 0.10$, kept if output $\geq 0.75$; H3 decoded search
$\geq 0.65$ (belief) or $\leq 0.35$ (ball). &
Entry 0.94 / 0.95; output 0.89 / 0.93; H3 0.50 / 0.48. &
H1 supported; H2 kept; H3 neither (sign metric biased by side offset; AUC post hoc; Sec.~\ref{sec:mechanism}). \\[2.5pt]
\textbf{E14} Goal locus &
Q: clean goal probe (600 items) and transmission through the predictor. R: G1 worst-subset entry
$\geq 0.75$ and $\geq$ three controls $+0.15$; G2 as H2 of E13; G3 decoded-search AUC. &
G1 ViT-H 0.767, ViT-L 0.740; output 0.71 / 0.67; G3 0.69 / 0.43 (H), 0.73 / 0.36 (L). &
G1 passes for ViT-H, 0.01 short for ViT-L; G2 intermediate; G3 neither (Sec.~\ref{sec:mechanism}). \\[2.5pt]
\textbf{E15} Pooled steering &
Q: writing belief/goal into predictor input, do they reach output and shift behavior? R: launch
premise $E_M \geq 0.25$; transmitted if $T_V \geq 0.5$; inert if $E_V$ CI within $\pm 0.10$. &
$E_M$ 0.46--0.66; $T_V$ 0.52--0.66; $E_V$ 0.012--0.019. &
Premise met; transmitted; inert. Post hoc: shared samples inflate $T_V$ (see E16). \\[2.5pt]
\textbf{E16} Split steering$^\dagger$ &
Q: E15 with directions and readouts fit on disjoint samples. R: as E15; input check in 0.75--1.33. &
$T_V$: goal H 0.45, belief L 0.47, H 0.41 (goal L 0.20, descriptive); $E_V$ 0.016--0.022. &
Partial transmission (41--47\%); behavior inert (Section~\ref{sec:mechanism}). \\[2.5pt]
\midrule
\multicolumn{4}{@{}l}{\textit{C. Fine-tuning, shortcuts, and localization (Section~\ref{sec:learn})}}\\[2pt]
\textbf{E17} Fine-tuning ($\Bone, \Om$) &
Q: fine-tuned on its L1 loss, can the predictor use belief ($\Bone$; omniscient $\Om$)? R: T1
conflict AUC $\geq 0.65$ and $\geq \Pz + 0.10$; T2 fixed FB $\geq 0.65$. &
T1 0.999; T2 1.000; $\Om$ 0.000. &
Learns and transfers to fixed stimuli; timing cue exposed by E19 (Section~\ref{sec:learn}). \\[2.5pt]
\textbf{E18} Steering $\Bone$ &
Q: does $\Bone$ act via the encoder's pooled belief direction? R: as E15; ``used'' if $E_V \geq 0.25$. &
$E_V$ 0.042. Post hoc natural shift: 3.47 launch units ($\Bone$) vs.\ 0.03 ($\Pz$). &
Inert. Pooled steering misses real use; behavior anchors non-use (Section~\ref{sec:mechanism}). \\[2.5pt]
\textbf{E19} Patching $\Bone$ &
Q: where does $\Bone$ read belief (400 minimal pairs)? R: premise $\Bone$ follows belief in
$\geq 90\%$ of pairs. &
69\%. Post hoc: 4--10 extra wait frames after a seen move drop $\Bone$ to 0.06--0.49. &
Premise failed; patching not interpreted. Exposed timing cue (Section~\ref{sec:learn}). \\[2.5pt]
\textbf{E20} Fine-tuning ($\Btwo$) &
Q: $\Btwo$, trained with padded durations: learning (T1), robustness (T2 on E17 conflict items),
and patching (T3). R: T1 as E17; T2 $\geq 0.65$; T3 as E19. &
T1 0.986; T2 0.994, but seen moves 0.737 and fixed TB 0.006; T3 premise 0.975, $f_\text{post}$
0.756, $f_\text{window}$ 0.208. &
Learns; T2 rule checked only missed moves (design flaw), so treated as non-robust. Reads post-event
tokens (Sec.~\ref{sec:learn}). \\[2.5pt]
\textbf{E21} Fine-tuning ($\Bthree$) &
Q: $\Bthree$, trained with equal home/away segments so presence is the sole cue. R: T1 seen/missed
$\geq 0.65$; T2 six one-move cells $\geq 0.65$; T3 patching as E19. &
T1 1.000 / 1.000; T2 five of six ($\Btwo$-timed seen moves 0.428); T3 premise 0.82. &
Learns; not fully robust; T3 premise not met (exploratory only; Sec.~\ref{sec:learn}). \\[2.5pt]
\textbf{E22} Patching $\Bthree^\ddagger$ &
Q: confirmatory patching of $\Bthree$ on 400 own-distribution pairs. R: premise $\geq 90\%$; reads
event if $f_\text{window} \geq 0.5$ (LB $> 0.25$) and $f_\text{post}$ UB $< 0.25$. &
Premise 100\% (shift 2.32); $f_\text{window}$ 1.002 (registered span); $f_\text{post}$ 0.004;
narrow window 0.374. &
Reads event span. Script window deviated from text; addendum written before recomputing (App.~\ref{app:window}). \\[2.5pt]
\midrule
\multicolumn{4}{@{}l}{\textit{D. External validity and frozen-encoder readouts (Section~\ref{sec:readout})}}\\[2pt]
\textbf{E23} 2D readout pilot &
Q: linear readout of frozen features trained on searches tested on fixed 2D FB/TB. R: ViT-H
$\geq 0.75$ on both; random $\leq 0.6$ on FB. &
0.78 / 0.985; random encoder 0.465. &
Success (pilot). \\[2.5pt]
\textbf{E24} Readout CIs \& 3D &
Q: bootstrap CIs for E23 and 3D replication. R: robust if both LBs $> 0.6$; 3D as E23. &
FB 0.78 [0.485, 0.865]; 3D FB 0.445. &
Not robust; 3D failed (rendering bug later fixed in E25). \\[2.5pt]
\textbf{E25} Temporal readouts &
Q: temporal readouts with wider timing in 2D/3D. R: success if random $\leq 0.6$ on FB and pixels do
not also pass. &
ViT-H 1.00; pixels 1.00 / 0.99; random 3D 0.71. Linear ViT-H readout 1.00 vs.\ random/pixels $\approx 0.5$. &
Not supported (pixels suffice). Linear readout cited in Section~\ref{sec:mechanism}. \\[2.5pt]
\textbf{E26} BOSS (ViT-H) &
Q: belief readout on real video (BOSS; ViT-H + GRU, official split). R: overall and beliefs-differ
acc.\ each $\geq$ best control $+0.10$, CIs $> 0$. &
$+0.097$ [0.030, 0.158]; beliefs differ $+0.045$ [$-0.055$, 0.117]. &
Below margin (Section~\ref{sec:readout}). \\[2.5pt]
\textbf{E27} BOSS CV (ViT-L)$^\dagger$ &
Q: 5-fold CV replication with ViT-L on the 240 BOSS train/val videos. R: as E26. &
$+0.36$ [0.31, 0.41]; beliefs differ $+0.26$ [0.21, 0.31]. &
Success; encoder chosen after E26, within-BOSS replication (Table~\ref{tab:readout}). \\[2.5pt]
\textbf{E28} BDIQA &
Q: false-belief attribution on BDIQA (198 videos; ViT-L + GRU). R: $\geq$ control $+0.10$, CI $> 0$,
own LB $> 0.5$. &
0.876 [0.827, 0.927]; $+0.25$ [0.17, 0.32]. &
Success (Table~\ref{tab:readout}). \\[2.5pt]
\textbf{E29} AGENT readout &
Q: frozen ViT-L GRU predicting AGENT displacements. R: F1 acc.\ $\geq 0.60$ and $\geq$ best control
$+0.05$ (CI $> 0$); F2 goals from familiarization. &
F1 0.800, $+0.068$ [0.000, 0.114]; F2 0.686, $+0.047$ [$-0.060$, 0.133]. &
F1 below rule (LB $= 0$); F2 not supported (Table~\ref{tab:readout}). \\[2.5pt]
\textbf{E30} AGENT follow-ups$^\dagger$ &
Q: follow-ups to E29: visual input only (G1), 10\% training data (G2). R: as F1. &
G1 $+0.032$ [$-0.036$, 0.100]; G2 $-0.009$ [$-0.091$, 0.050]. &
Neither supported. \\[2.5pt]
\textbf{E31} VideoMAE transfer &
Q: is belief encoding specific to JEPA? VideoMAE-L on E12 probe, BDIQA, BOSS. R: as E12, E28, E27. &
Probe 0.780 ($+0.29$); BDIQA 0.773 ($+0.15$); BOSS $+0.15$, beliefs differ $+0.11$. &
All three succeed (App.~\ref{app:more}). \\[2.5pt]
\textbf{E32} V-JEPA~1 \& DINOv2 &
Q: same three tests for V-JEPA~1 ViT-L and DINOv2-B/L/g. R: as E31. &
V-JEPA~1: probe 0.760, BDIQA $+0.23$, BOSS beliefs differ $+0.076$. DINOv2: probe premise fails
(location 0.51--0.52); BDIQA $+0.18$--$+0.21$; BOSS $+0.29$--$+0.30$. &
V-JEPA~1 passes two of three; DINOv2 readouts succeed on BDIQA/BOSS (Sec.~\ref{sec:readout}, App.~\ref{app:more}). \\
\end{longtable}
}

\end{document}